\documentclass[conference]{IEEEtran}
\IEEEoverridecommandlockouts
\usepackage{times}
\usepackage{amsmath,amssymb}
\usepackage{algorithm,algpseudocode}
\usepackage{array,booktabs,multirow,tabularx}
\usepackage{graphicx}
\usepackage{flafter}
\usepackage[table]{xcolor}
\usepackage[numbers,sort&compress]{natbib}
\usepackage[bookmarks=true,hidelinks]{hyperref}
\usepackage{etoolbox}
\definecolor{BenchmarkGreen}{HTML}{28664F}
\definecolor{BenchmarkTint}{HTML}{EDF6F0}

\newcommand{\benchmarkTableStyle}{%
  \fontsize{9}{10.6}\selectfont
  \setlength{\tabcolsep}{1.5pt}%
  \setlength{\heavyrulewidth}{0.5pt}%
  \setlength{\lightrulewidth}{0.3pt}%
  \setlength{\aboverulesep}{2pt}%
  \setlength{\belowrulesep}{2pt}%
  \renewcommand{\arraystretch}{1.08}%
}

\newcommand{\benchmarkMetricValue}[1]{\textcolor{BenchmarkGreen}{\textbf{#1}}}
\newcommand{\benchmarkOurs}[1]{\textcolor{BenchmarkGreen}{\textbf{#1}}}

\newcommand{\benchmarkNote}[1]{%
  \par\vspace{2pt}\noindent
  \begin{minipage}{\linewidth}
    \fontsize{8}{9.5}\selectfont #1
  \end{minipage}%
}

\hypersetup{
  pdftitle={Ego-MINT: Learning Generalist Manipulation Policies from Ego-Centric Human and Robot Data},
  pdfauthor={Renming Huang, Junxi Lai, Cewu Lu, Siwei Chen, Panpan Cai},
  pdfkeywords={Robot learning, human demonstrations, behavioral intent}
}

\makeatletter
\AtBeginDocument{%
  \patchcmd{\PDF@FinishDoc}{/Subject(\@pdfsubject)}{}{}%
    {\PackageWarning{subject-metadata}{Keeping default PDF metadata}}%
}
\makeatother

\begin{document}
\title{Ego-MINT: Learning Generalist Manipulation Policies from Ego-Centric Human and Robot Data}
\author{%
  \IEEEauthorblockN{%
    \large\bfseries
    Renming Huang\textsuperscript{1,2}, Junxi Lai\textsuperscript{1,2}, Cewu Lu\textsuperscript{1,2}, Siwei Chen\textsuperscript{3}, Panpan Cai\textsuperscript{1,2}\IEEEauthorrefmark{2}}
  \IEEEauthorblockA{\textsuperscript{1}Shanghai Jiao Tong University \qquad \textsuperscript{2}Shanghai Innovation Institute \qquad \textsuperscript{3}Autolife Robotics}
  \IEEEauthorblockA{%
    \textbf{Project Page:}~%
    \href{https://renming-huang.github.io/EgoMINT/}{\textcolor{BenchmarkGreen}{renming-huang.github.io/EgoMINT}}}
  \thanks{\IEEEauthorrefmark{2}Corresponding author.}%
}
\IEEEaftertitletext{\vspace{-1.1\baselineskip}}
\maketitle
\pdfbookmark[1]{Abstract}{abstract}
\begin{abstract}
Training a foundational vision--language--action (VLA) policy across robot demonstrations, human demonstrations, and unlabeled egocentric videos faces embodiment mismatch and asymmetric supervision.
Under this heterogeneity, exact trajectories rarely transfer, whereas abstract behaviors do.
To this end, we introduce Ego-MINT, trained on \mbox{11,128\,h} of heterogeneous robot and human data.
Ego-MINT maps human hands to virtual parallel-jaw grippers, anchors actions in the initial head-camera frame, and encodes videos and actions into a shared coarse-to-fine behavior vocabulary via latent alignment and cross-modal reconstruction.
The policy performs next-scale autoregressive behavior-token prediction, trained with adaptive prefixes for videos and full sequences for actions, and uses a flow-matching expert to ground the behavior tokens in continuous actions.
Experiments show that Ego-MINT outperforms representative foundation policies such as $\pi_{0.5}$ and GR00T in multi-task learning across LIBERO, RoboTwin, and RoboCasa365 and achieves significantly stronger out-of-distribution performance. Real-robot experiments show that Ego-MINT learns effectively from new human-robot data mixture.

\end{abstract}
\IEEEpeerreviewmaketitle

\begin{figure*}[!t]
\centering
\includegraphics[width=\textwidth,keepaspectratio]{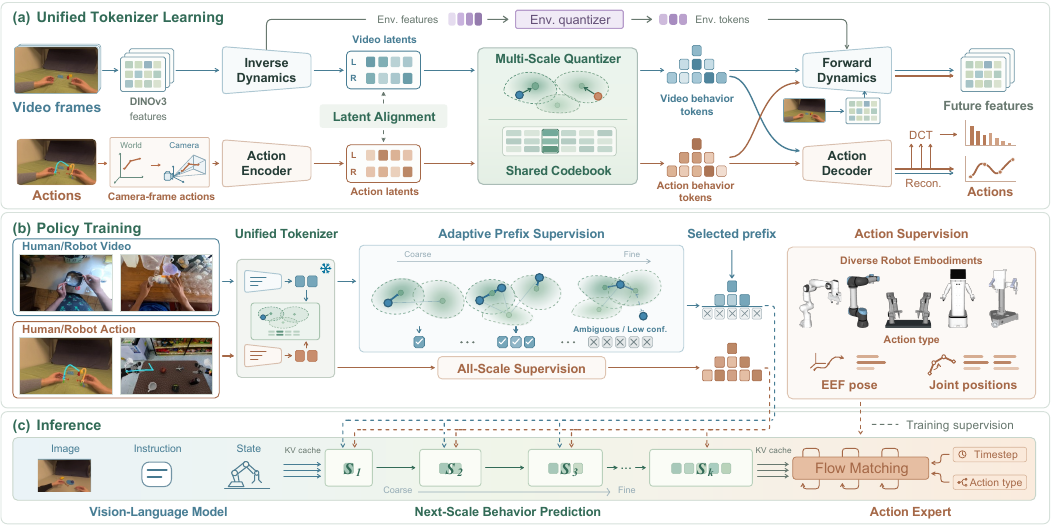}
\caption{\textbf{Overview of Ego-MINT.}
\textbf{(a)} A unified tokenizer maps videos and actions into shared behavior tokens, from coarse intent to fine execution details.
\textbf{(b)} The policy learns from reliable video token prefixes and all-scale action tokens, while robot actions train the action expert.
\textbf{(c)} The policy predicts behavior tokens from coarse to fine, and the action expert converts them into robot actions using current observations.}
\label{fig:framework}
\end{figure*}

\section{Introduction}
\label{sec:introduction}
Generalist robotic manipulation requires broad behavioral coverage across objects, scenes, and tasks, yet teleoperated robot demonstrations remain expensive to scale.
Simulation, egocentric human demonstrations~\citep{kareer2025egomimic,li2026scalable,punamiya2026egoverse}, and everyday in-the-wild videos offer greater diversity at lower collection cost.
Harnessing this heterogeneous mixture to train a foundation vision--language--action (VLA) policy~\citep{intelligence2025pi_,bjorck2025gr00t} faces two critical bottlenecks:
(a) \emph{embodiment mismatch}---differences between human hands and robot grippers and between moving head cameras and fixed camera mounts, and
(b) \emph{supervision asymmetry}---robot data provide joint and end-effector trajectories, human demonstrations provide noisy video-estimated hand poses, and in-the-wild videos lack action labels.

Existing methods for bridging human and robot experience have yet to close these gaps.
Policies trained jointly on human and robot trajectories~\citep{kareer2025egomimic,li2026scalable} rely on tight motion correspondence, which breaks down when morphology diverges or action labels are missing.
Latent-action approaches~\citep{ye2025latent,zhang2026clap,chen2026unit} extract motion abstractions from video,  yet noisy, morphology-shifted video supervision can pull policy learning away from precise robot control.
A core observation is, what transfers cleanly  is the abstract behavior, not the exact execution trajectory.
Following this principle, MINT~\citep{huang2026mimic} disentangles behavioral intent from execution details in a learned action token space, but it targets generalization and transfer within a single embodiment, and strictly requires robot action labels.

We introduce Ego-MINT (Fig.~\ref{fig:framework}), a framework for training a foundational VLA policy on heterogeneous manipulation data spanning \mbox{3,218\,h} of real robot demonstrations, \mbox{4,077\,h} of simulation, \mbox{1,933\,h} of action-labeled human video, and \mbox{1,900\,h} of unlabeled in-the-wild egocentric video (Table~\ref{tab:data-composition}).
Ego-MINT first aligns human and robot data by mapping human hands to gripper geometry and expressing action targets in the head camera's coordinate frame.
Like MINT~\citep{huang2026mimic}, Ego-MINT uses multi-scale quantization to build a coarse-to-fine behavior token representation.
Unlike MINT, it learns a \emph{shared} vocabulary across video and action demonstrations via cross-modal reconstruction and feature alignment.
To train the policy, we supervise next-scale behavior token prediction with adaptive prefixes for video demonstrations and full sequences for action demonstrations, then use flow matching on robot data to ground behavior tokens into continuous actions.

Results show that Ego-MINT successfully aligns video and action latents of abstract behaviors.
Across simulation benchmarks, Ego-MINT outperforms representative foundation models such as $\pi_{0.5}$ and GR00T.
In multi-task learning settings, Ego-MINT reaches 98.95\% success on LIBERO, 91.90\% on RoboTwin Clean, 91.20\% on RoboTwin Random, and 61.10\% on RoboCasa365.
In OOD generalization settings, Ego-MINT trained on LIBERO achieves 85.78\% success directly on LIBERO-Plus.
Under cross-layout generalization, Ego-MINT achieves 35.10\% on average on RoboCasa365 and 52.60\% on RoboTwin Clean-to-Random.
On a real robot, Ego-MINT averages 91.25\% success across unseen layouts using 30 demonstrations per task. On new tasks with a single robot demonstration, adding unlabeled human videos consistently raises success, showing that Ego-MINT learns effectively from mixed human-robot data.

\section{Related Work}
\label{sec:related}

\noindent\textbf{Learning from Human Demonstrations.}
Human-video learning can transfer experience through motion-based supervision.
EgoMimic~\citep{kareer2025egomimic} co-trains on human and robot trajectories, while VITRA~\citep{li2026scalable} converts everyday activities into action-supervised demonstrations.
Ego-MINT transfers human experience through shared behavioral intent rather than precise motion correspondence.

\noindent\textbf{Latent Action Representation.}
LAPA~\citep{ye2025latent} learns latent action tokens from videos.
CLAP~\citep{zhang2026clap} learns contrastive correspondence between visual and robot-action latents, while UniT~\citep{chen2026unit} learns fused visual--motor representations for policy prediction.
Ego-MINT aligns videos and actions in a coarse-to-fine behavior space, so that the policy learns to reason from shared behavioral intent to robot execution using both human and robot experience.

\section{Data Sources for Robotic Manipulation}
\label{sec:data}

Our training data comprise robot demonstrations, human demonstrations with estimated actions, and in-the-wild egocentric videos (Table~\ref{tab:data-composition}).
Together, they cover a wide range of robot and human embodiments, tasks, and scenes.
\begin{table}[!t]
  \centering
  \caption{Training Data Corpus for Ego-MINT.}
  \label{tab:data-composition}
  \fontsize{7.8}{10}\selectfont
  \setlength{\tabcolsep}{1pt}
  \renewcommand{\arraystretch}{1.15}
  \begin{tabular*}{\columnwidth}{@{\extracolsep{\fill}}llcr@{}}
    \toprule
    Data Type & Data Sources & Action Label & Time \\
    \midrule
    Real & RH20T, AgiBotWorld-Beta, DROID & EEF + Joint & 3,218.05~h \\
    Simulation & InternData-A1, GenieSim, RoboCasa365 & EEF + Joint & 4,077.32~h \\
    Human & EgoDex, VITRA, EgoVerse & Estimated EEF & 1,933.27~h \\
    In-the-Wild & Ego4D, RekaDaily, EgoLife & None & 1,899.51~h \\
    \bottomrule
  \end{tabular*}
\end{table}

\subsection{Robotic Datasets}
\label{sec:robot-data}
\noindent\textbf{Real-world data.}
We collate three real-world robot manipulation datasets with joint and end-effector trajectories and head-camera intrinsics and extrinsics.
These include RH20T~\citep{fang2024rh20t} for single-arm, contact-rich tabletop manipulation, AgiBotWorld-Beta for long-horizon dual-arm mobile manipulation, and DROID~\citep{khazatsky2024droid} for table-top manipulation across diverse tasks and scenes.

\noindent\textbf{Simulation data.}
We include simulation data from InternData-A1~\citep{tian2026interndata}, GenieSim, and RoboCasa365~\citep{nasiriany2026robocasa365}.
Compared with real-world data collection, simulation increases physical and visual diversity through domain randomization of object properties and scene appearance, and typically produces larger sets of demonstrations through automatic generation~\citep{mandlekar2023mimicgen}.

\subsection{Egocentric Human Datasets}
\label{sec:human-data}
\noindent\textbf{Labeled human demonstrations.}
We collate egocentric videos of human hand manipulation from EgoDex~\citep{hoque2026egodex}, VITRA~\citep{li2026scalable}, and EgoVerse~\citep{punamiya2026egoverse}.
The videos are labeled with trajectories of both hands estimated from video, along with head-camera intrinsics and extrinsics.

\noindent\textbf{In-the-wild videos.}
We further include egocentric videos from Ego4D~\citep{grauman2022ego4d}, RekaDaily~\citep{RekaDaily-10k}, and EgoLife~\citep{yang2025egolife}, showing people performing everyday activities at home and at work.
These are standalone videos without hand trajectory annotations.

\subsection{Human-Robot Data Alignment}
\label{sec:data-alignment}
Human and robot demonstrations differ in both gripper geometry and reference coordinate frames.
Egocentric human videos also exhibit more frequent and salient head motion than robot demonstrations.
We therefore use an aligned gripper representation for humans and robots, and  align action targets with the visual input by directly expressing them in the observer's coordinate frame.

\noindent\textbf{Hand-to-Gripper Alignment.}
We convert each hand to a virtual parallel-jaw gripper using the 3D keypoints of the thumb, index, and middle fingertips, $\mathbf p_j^{\mathrm{th}}$, $\mathbf p_j^{\mathrm{idx}}$, and $\mathbf p_j^{\mathrm{mid}}$, and the wrist, $\mathbf p_j^{\mathrm{wr}}$~\citep{yuan2026qwen}.
The two jaws of the virtual gripper are defined by the thumb tip $\mathbf p_j^{\mathrm{th}}$ and a combined index-and-middle fingertip computed as $\mathbf p_j^{\mathrm{pg}}=0.7\mathbf p_j^{\mathrm{idx}}+0.3\mathbf p_j^{\mathrm{mid}}$.
We then compute the gripper center as $\mathbf p_j=\tfrac12(\mathbf p_j^{\mathrm{th}}+\mathbf p_j^{\mathrm{pg}})$, the opening as $g_j=\|\mathbf p_j^{\mathrm{th}}-\mathbf p_j^{\mathrm{pg}}\|_2$, and the gripper orientation from the wrist-to-jaw direction $\mathbf p_j^{\mathrm{pg}}-\mathbf p_j^{\mathrm{wr}}$.

\noindent\textbf{Camera-Frame Action Representation.}
For each action chunk, we express the gripper's end-effector poses in the head-camera frame at the first time step $t_0$~\citep{punamiya2026egoverse}.
For each future time step $t$, the end-effector pose transforms as
\begin{equation}
 P^{c_{t_0}}_{\mathrm{ee},t}
 = T^{c_{t_0}}_{c_t} T^{c_t}_w P^w_{\mathrm{ee},t}.
 \label{eq:camera-transform}
\end{equation}
Here, $w$ denotes the world frame and $c_t$ the head-camera frame at time $t$.
$P^w_{\mathrm{ee},t}$ is the $\mathrm{SE}(3)$ end-effector pose at time $t$ expressed in the world frame, provided by the datasets.
The transform $T^{c_t}_w$ maps a pose from the world frame $w$ to the camera frame $c_t$, and $T^{c_{t_0}}_{c_t}$ maps it from $c_t$ to the initial camera frame $c_{t_0}$.
The result $P^{c_{t_0}}_{\mathrm{ee},t}$ is the gripper pose at time $t$ expressed in the initial camera frame.

\section{Unified Video--Action Tokenizer}
\label{sec:method}
\label{sec:setting}
\label{sec:representation}
We first train a unified tokenizer to encode video and action inputs independently, mapping both modalities to a common vocabulary of coarse-to-fine behavior tokens (Fig.~\ref{fig:framework}).
The tokenizer uses a shared multi-scale quantizer and is trained with cross-modal feature alignment and four within-modal and cross-modal reconstruction paths.

\subsection{Video and Action Encoding}
For video input, an \emph{inverse dynamics encoder} $E_v$ encodes its video frames into a latent representation of the underlying behavior.
For a video clip spanning the action chunk horizon $H$, a frozen DINOv3 encoder $\Phi$ first extracts a feature $F_j=\Phi(I_j)$ from each frame $I_j$, for $j=0,\ldots,N$.
A spatiotemporal Transformer with learned queries then encodes the full feature sequence $F_{0:N}$ into a latent feature $f_v$ (\emph{video latents}).
The encoder also outputs a separate set of environment features $f_{\mathrm{env}}$ to disentangle manipulation behavior from static scene information:
\begin{subequations}\label{eq:visual-action-encoding}
\begin{equation}
 (f_v,f_{\mathrm{env}})=E_v(F_{0:N}).
\end{equation}

For action input, the \emph{action encoder} $E_a$, with weights shared across arms, maps the camera-frame actions $A=(A^L,A^R)$ to a set of latent features $f_a$ (\emph{action latents}):
\begin{equation}
 f_a=E_a(A).
\end{equation}
\end{subequations}

\subsection{Multi-Scale Residual Quantization}
Next, video latents $f_v$ and action latents $f_a$ are quantized using a \emph{shared multi-scale quantizer} $Q$, producing \emph{video behavior tokens} and \emph{action behavior tokens}, respectively.
For each modality and each arm, the latent feature $f$ is mapped to a coarse-to-fine hierarchy of behavior tokens:
\[
 (\mathbf s_1,\ldots,\mathbf s_K)=Q(f).
\]
Here, $\mathbf s_k$ is the token group at scale $k$, with token counts increasing from $n_1$ to $n_K$.
All scales share the codebook $\mathcal C$.

We obtain this hierarchy through multi-scale residual quantization~\citep{huang2026mimic}, starting from $\hat f_0=0$.
At scale $k$, we downsample the residuals of the input feature to obtain the residual embedding $r_k=\operatorname{Down}_k(f-\hat f_{k-1})$.
Nearest-neighbor lookup in the shared codebook $\mathcal C$ assigns the closest-matching token indices $\mathbf s_k=Q_{\mathcal C}(r_k)$, producing quantized embeddings $e_k=\mathcal C[\mathbf s_k]$.
We map these quantized embeddings back to the input feature resolution with $R_k$, to obtain the quantized feature as $\hat f_k=\hat f_{k-1}+R_k(e_k)$.
The final quantized feature $\hat f_K$ corresponds to the full behavior token hierarchy $(\mathbf s_1,\ldots,\mathbf s_K)$.
We denote $\hat f_K$ for video and action inputs by $Z_v$ and $Z_a$, respectively.
A separate quantizer produces environment tokens with quantized features $Z_{\mathrm{env}}=Q_{\mathrm{env}}(f_{\mathrm{env}})$.

\subsection{Cross-Modal Reconstruction}
The quantized features can be used for both in-modality and cross-modal reconstruction.
The \emph{action decoder} $D_a$ uses either quantized behavior feature $Z_v$ or $Z_a$ to reconstruct the action chunk $A$. The \emph{forward dynamics decoder} $D_v$ uses the same quantized behavior features to predict the DINOv3 features $F_{1:N}$ of the subsequent video frames, conditioned on the first-frame DINOv3 features $F_0$ and the quantized environment features $Z_{\mathrm{env}}$.
This yields four reconstruction paths:
\begin{equation}
 \begin{alignedat}[b]{2}
 \hat A_{a\to a}&=D_a(Z_a),&\,
 \hat A_{v\to a}&=D_a(Z_v),\\
 \hat F_{v\to v}&=D_v(Z_v, F_0,Z_{\mathrm{env}}),&\,
 \hat F_{a\to v}&=D_v(Z_a, F_0,Z_{\mathrm{env}}).
 \end{alignedat}
 \label{eq:cross-reconstruction}
\end{equation}

\subsection{Training Objective}
The tokenizer jointly minimizes the pre-quantization feature alignment loss, the quantization loss, and the reconstruction losses.
For pre-quantization feature alignment, we minimize
\begin{equation}
 \mathcal L_{\mathrm{align}}
 =\lVert f_v-\operatorname{sg}(f_a)\rVert_2^{2}
 +\rho\lVert\operatorname{sg}(f_v)-f_a\rVert_2^{2}.
 \label{eq:feature-alignment}
\end{equation}
Here, $\operatorname{sg}$ denotes stop-gradient. This loss is applied only to data with paired video and action annotations, bringing the corresponding latents closer together.
For quantizer training, we use the vector quantization loss~\citep{van2017neural}
\begin{equation}
 \mathcal L_{\mathrm{quant}}
 =\sum_{(r,e)}\bigl[\lVert\operatorname{sg}(r)-e\rVert_2^2
 +\lVert r-\operatorname{sg}(e)\rVert_2^2\bigr],
\end{equation}
pulling the input residual features $r$ and their quantized embeddings $e$ toward each other.
For in-modality reconstruction, the reconstruction loss is
\begin{equation}
 \mathcal L_{\mathrm{in}}
 =\lVert\hat F_{v\to v}-F_{1:N}\rVert_2^2
 +\lVert\hat A_{a\to a}-A\rVert_2^2+\mathcal L_{\mathrm{DCT}}.
 \label{eq:reconstruction-losses}
\end{equation}
Here, $\hat F_{v\to v}$ denotes the reconstructed DINOv3 features from the input video, and $\hat A_{a\to a}$ denotes the reconstructed action chunk from the input actions.
We adopt the frequency-domain reconstruction from MINT~\citep{huang2026mimic}, defined as $\mathcal L_{\mathrm{DCT}}=\sum_{k=1}^{K}\lambda_k\lVert\operatorname{DCT}(\hat A_{a\to a}^{(k)})-\operatorname{DCT}(A)\rVert_2$.
Here, $\hat A_{a\to a}^{(k)}$ is the action chunk reconstructed from the prefix tokens at scale $k$, DCT is the discrete cosine transform along time, and $\lambda_k$ weights the loss at scale $k$.
Finally, the cross-modal loss supervises both video-to-action and action-to-video reconstruction:
\begin{equation}
 \mathcal L_{\mathrm{cross}}
 =\lVert\hat A_{v\to a}-A\rVert_2^2
 +\lVert\hat F_{a\to v}-F_{1:N}\rVert_2^2.
\end{equation}
Bringing these terms together, we obtain the joint loss
\begin{equation}
 \mathcal L_{\mathrm{tok}}
 =\mathcal L_{\mathrm{align}}+\mathcal L_{\mathrm{quant}}
  +\mathcal L_{\mathrm{in}}+\mathcal L_{\mathrm{cross}}.
 \label{eq:tokenizer-loss}
\end{equation}

\begin{table*}[!t]
  \centering
  \definecolor{StandardBlue}{HTML}{477D94}
  \setlength{\abovecaptionskip}{1pt}
  \caption{Performance on simulation benchmarks in \textcolor{StandardBlue}{multi-task learning} and \textcolor{BenchmarkGreen}{generalization} settings.}
  \vspace{-6pt}
  \label{tab:simulation-benchmarks}
  \label{tab:in-distribution-benchmarks}
  \label{tab:generalization-benchmarks}
  \benchmarkTableStyle
  \setlength{\aboverulesep}{1.5pt}\setlength{\belowrulesep}{1.5pt}
  \setlength{\tabcolsep}{0.5pt}
  \renewcommand{\arraystretch}{1.14}
  \definecolor{ScratchGreen}{HTML}{527D68}
  \makeatletter
  \def\benchmarkRowTint{\leavevmode\rlap{\color{BenchmarkTint}\vrule width\benchmarkPanelWidth height\ht\@arstrutbox depth\dp\@arstrutbox}}
  \makeatother
  \begin{minipage}[t]{207pt}
    \edef\benchmarkPanelWidth{\the\linewidth}
    \begin{tabular}[t]{@{}>{\raggedright\arraybackslash}p{47pt}>{\centering\arraybackslash}p{34pt}>{\centering\arraybackslash}p{60pt}>{\centering\arraybackslash}p{31pt}>{\centering\arraybackslash}p{31pt}@{}}
      \toprule
      \textcolor{StandardBlue}{\textbf{Multi-Task}} & LIBERO & RoboCasa365-T & \multicolumn{2}{c}{RoboTwin} \\
      \cmidrule(l{1pt}r{1pt}){1-1}\cmidrule(l{1pt}r{1pt}){2-2}\cmidrule(l{1pt}r{1pt}){3-3}\cmidrule(l{1pt}r{1pt}){4-5}
      Method & Average & Average & Clean & Random \\
      \midrule
      $\pi_{0.5}$ &  96.85 &  37.00 &  82.70 &  76.80 \\
      MINT &  98.30 &  33.34 &  84.80 &  82.30 \\
      StarVLA-$\alpha$ &  96.60 &  33.32 &  88.18 &  88.32 \\
      GR00T-N1.5 &  86.50 &  43.70 &  89.34 &  88.34 \\
      \benchmarkRowTint\benchmarkOurs{Ego-MINT} &  \benchmarkMetricValue{98.95} &  \benchmarkMetricValue{61.10} &  \benchmarkMetricValue{91.90} &  \benchmarkMetricValue{91.20} \\
      \bottomrule
    \end{tabular}
  \end{minipage}\hfill
  \begin{minipage}[t]{303pt}
    \setlength{\tabcolsep}{0.5pt}
    \edef\benchmarkPanelWidth{\the\linewidth}
    \begin{tabular}[t]{@{}>{\raggedright\arraybackslash}p{48pt}>{\centering\arraybackslash}p{51pt}>{\centering\arraybackslash}p{27.5pt}>{\centering\arraybackslash}p{33.5pt}>{\centering\arraybackslash}p{34.5pt}>{\centering\arraybackslash}p{28.5pt}>{\centering\arraybackslash}p{38pt}>{\centering\arraybackslash}p{35pt}@{}}
      \toprule
      \textcolor{BenchmarkGreen}{\textbf{Generalize}} & LIBERO-Plus & \multicolumn{4}{c}{RoboCasa365-Pretrain} & RoboTwin & CALVIN \\
      \cmidrule(l{1pt}r{1pt}){1-1}\cmidrule(l{1pt}r{1pt}){2-2}\cmidrule(l{1pt}r{1pt}){3-6}\cmidrule(l{1pt}r{1pt}){7-7}\cmidrule(l{1pt}r{1pt}){8-8}
      Method & Average & Atomic & Comp.-S & Comp.-U & Avg. & C$\to$R & ABC$\to$D \\
      \midrule
      $\pi_{0.5}$ & 84.40 & 39.60 & 7.10 & 1.20 & 16.90 & 46.00 & 4.313 \\
      ABot-M0 & 80.50 & -- & -- & -- & -- & 36.00 & 4.027 \\
      GR00T$^{\dagger}$ & 74.43 & 51.10 & 9.40 & 1.70 & 21.90 & 20.70 & 4.244 \\
      \textcolor{ScratchGreen}{Ego-MINT-S} & 82.68 & 57.40 & 21.20 & 5.40 & 29.20 & 37.80 & 4.542 \\
      \benchmarkRowTint\benchmarkOurs{Ego-MINT} & \benchmarkMetricValue{85.78} & \benchmarkMetricValue{63.80} & \benchmarkMetricValue{27.20} & \benchmarkMetricValue{10.60} & \benchmarkMetricValue{35.10} & \benchmarkMetricValue{52.60} & \benchmarkMetricValue{4.602} \\
      \bottomrule
    \end{tabular}
  \end{minipage}
  \benchmarkNote{Comp.-S/U: Composite-Seen/Composite-Unseen.
  GR00T$^{\dagger}$: N1.7 on LIBERO-Plus/RoboTwin; N1.6 on RoboCasa365/CALVIN.}
\end{table*}

\begingroup
\setlength{\abovedisplayskip}{4pt}
\setlength{\belowdisplayskip}{4pt}
\setlength{\abovedisplayshortskip}{0pt}
\setlength{\belowdisplayshortskip}{4pt}
\section{Ego-MINT Policy Learning}
\label{sec:policy}
\label{sec:reasoning}
The Ego-MINT policy (Fig.~\ref{fig:framework}(c)) maps multi-view image observations of the scene and a language instruction for the task, together with the robot state when available, to an executable action chunk.
A PaliGemma-2.6B~\citep{beyer2024paligemma} backbone with a SigLIP visual encoder, initialized from $\pi_{0.5}$~\citep{intelligence2025pi_}, produces the vision--language context $c_t$.
Conditioned on $c_t$, the policy predicts coarse-to-fine behavior tokens $\mathbf s=(\mathbf s_1,\ldots,\mathbf s_K)$ through next-scale autoregression:
\begin{equation}
 p_\theta(\mathbf s\mid c_t)
 =\prod_{k=1}^{K}p_\theta(\mathbf s_k\mid c_t,\mathbf s_{<k}),
 \label{eq:next-scale-prediction}
\end{equation}
Here, $\mathbf s_k=[\mathbf s_k^L;\mathbf s_k^R]$ groups the left- and right-arm tokens at scale $k$, and $\mathbf s_{<k}$ contains all prefix tokens available at that scale. Tokens within each scale are predicted in parallel.
Conditioned on both $\mathbf s$ and $c_t$, a flow-matching action expert generates the continuous action chunk $A$.
The autoregressive token predictor and the flow-matching action expert are both 300M-parameter Gemma-style Transformers.
The backbone and experts interact through layerwise self-attention.
The policy is trained with the two supervision losses (Fig.~\ref{fig:framework}(b)) described below.

\subsection{Behavior Token Supervision with Adaptive Prefix}
\label{sec:human-supervision}
\begin{figure}[!t]
  \centering
  \setlength{\abovecaptionskip}{2pt}
  \includegraphics[width=\linewidth,keepaspectratio]{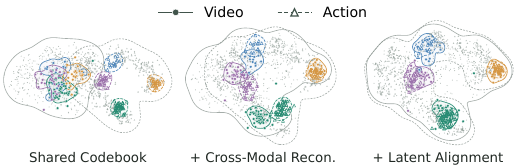}
  \caption{\textbf{Visual--action representation alignment.}
  t-SNE of video and action latents ($f_v,f_a$) from 512 validation pairs.
Colored pairs (128):
  \textcolor[HTML]{258B72}{\textit{move up}},
  \textcolor[HTML]{4E86BA}{\textit{move down}},
  \textcolor[HTML]{D59642}{\textit{rotate}}, and
  \textcolor[HTML]{9A6EAA}{\textit{grasp}}.}
  \label{fig:tokenizer}
\end{figure}

Given either a demonstrated manipulation video or an action chunk, we use the shared multi-scale quantizer $Q$ to extract its coarse-to-fine behavior tokens for direct supervision.
For videos, we additionally truncate the token hierarchy based on quantization confidence and ambiguity.
A quantization assignment has low confidence if the distance to the closest codebook embedding exceeds a threshold.
The assignment is ambiguous if the two closest embeddings are at similar distances.
We check the video behavior tokens scale by scale, from coarse to fine, and exclude the first scale that fails either test and all finer scales, yielding an adaptive prefix $\mathcal T$ for behavior token supervision.
Given $\mathcal T$, the autoregressive token-prediction loss is defined as
\begin{equation}
 \mathcal L_{\mathrm{AR}}
 =-\sum_{i\in\mathcal T}
 \log p_\theta(s_i\mid c_t,\mathbf s_{<k_i}),
 \label{eq:autoregressive-loss}
\end{equation}

\subsection{Action Chunk Supervision}
Action chunk demonstrations are also used to supervise action generation.
Given an action chunk demonstration $A$, we first add Gaussian noise to it: $X_\tau=(1-\tau)A+\tau\epsilon$, with $\epsilon\sim\mathcal N(0,\mathbf I)$ and $\tau\sim\mathcal U[0,1]$. The action expert $v_\psi$ is then trained to denoise the perturbed action chunk using the flow-matching loss:
\begin{equation}
 \mathcal L_{\mathrm{FM}}
 =\mathbb E_{\tau,\epsilon}\!\left[
 \big\lVert v_\psi(X_\tau,\tau\mid c_t,\mathbf s)-(\epsilon-A)\big\rVert_2^2\right].
 \label{eq:flow-matching}
\end{equation}
\subsection{Overall Policy Training Objective}
\label{sec:policy-objective}
\label{sec:policy-architecture}
The overall training objective of Ego-MINT is thus
\begin{equation}
 \mathcal L_{\mathrm{policy}}
 =\mathbb E_{x\sim\mathcal D}[\mathcal L_{\mathrm{AR}}(x)]
 +\lambda_{\mathrm{FM}}
   \mathbb E_{x\sim\mathcal D_r}[\mathcal L_{\mathrm{FM}}(x)],
 \label{eq:policy-loss}
\end{equation}
where $\lambda_{\mathrm{FM}}$ weights action chunk supervision. Next-scale behavior prediction uses all human, robot, and in-the-wild data $\mathcal D$, and action expert training uses the robot subset $\mathcal D_r$.

\endgroup

\section{Experiments}
\label{sec:experiments}
We evaluate visual--action alignment, simulation performance, and real-world learning with limited robot demonstrations and additional human data.

\subsection{Video--Action Feature Alignment}
\label{sec:tokenizer-ablation}
Figure~\ref{fig:tokenizer} visualizes the video and action latents produced by the tokenizer for 512 paired robot demonstrations and highlights clusters corresponding to \emph{move up}, \emph{move down}, \emph{rotate}, and \emph{grasp}.
With codebook sharing alone, video and action latents remain separated by modality.
Cross-modal reconstruction improves cluster alignment, but individual video--action feature pairs still show substantial mismatch.
Adding the direct latent alignment loss brings the video and action latents of the plotted pairs into close correspondence.

\subsection{Performance on Simulation Benchmarks}
\label{sec:heterogeneous-results}
\label{sec:experimental-setup}
\label{sec:generalization-benchmarks}
\noindent\textbf{Benchmarks.}
We evaluate on LIBERO~\citep{liu2023libero}, RoboTwin~\citep{chen2025robotwin2}, RoboCasa365~\citep{nasiriany2026robocasa365}, and CALVIN~\citep{mees2022calvin} in two settings.
1) In the \emph{multi-task setting}, we train and evaluate directly on LIBERO, RoboTwin Random, RoboTwin Clean, and the RoboCasa365 target domain (RoboCasa365-T).
2) In the \emph{generalization setting}, we train on LIBERO and test on LIBERO-Plus~\citep{fei2025libero}, train on RoboTwin Clean and test on RoboTwin Random~\citep{yuan2026qwen}, and train on CALVIN scenes ABC and test on scene D.
We also report generalization to seen and unseen tasks in new scene layouts on RoboCasa365-Pretrain.

\noindent\textbf{Baselines.}
We compare against representative generalist VLA policies, including $\pi_{0.5}$~\citep{intelligence2025pi_}, GR00T~\citep{bjorck2025gr00t}, StarVLA-$\alpha$~\citep{ye2026starvla}, and ABot-M0~\citep{yang2026abot}.
All four are trained on large-scale datasets.
We further compare with MINT~\citep{huang2026mimic}, a VLA policy with multi-scale action tokenization and next-scale prediction, closest to our work but without pretraining on mixed human--robot data.
For the above, we use the benchmark results reported in their original papers.
For the generalization setting, we additionally evaluate Ego-MINT-S, which omits pretraining.

\noindent\textbf{Results.}
Ego-MINT outperforms all baselines in both settings (Table~\ref{tab:simulation-benchmarks}).
Notably, in the multi-task setting, it achieves 61.10\% success on RoboCasa365 versus 43.70\% for the strongest baseline.
In the generalization setting, pretrained Ego-MINT substantially improves over Ego-MINT-S on RoboTwin C$\to$R (37.80\% to 52.60\%) and RoboCasa365's unseen composite tasks (5.40\% to 10.60\%), supporting the benefit of large-scale heterogeneous pretraining.

\subsection{Real-World Experiments}
\label{sec:human-control}
\label{sec:mechanism-analysis}
\begin{figure}[!t]
  \centering
  \begingroup
  \newcommand{\taskpanel}[3]{%
    \begin{minipage}[t]{0.247\linewidth}
      \centering
      {\scriptsize (#2) #3\par}
      \vspace{1pt}
      #1\par
    \end{minipage}%
  }
  \taskpanel{\includegraphics[width=\linewidth]{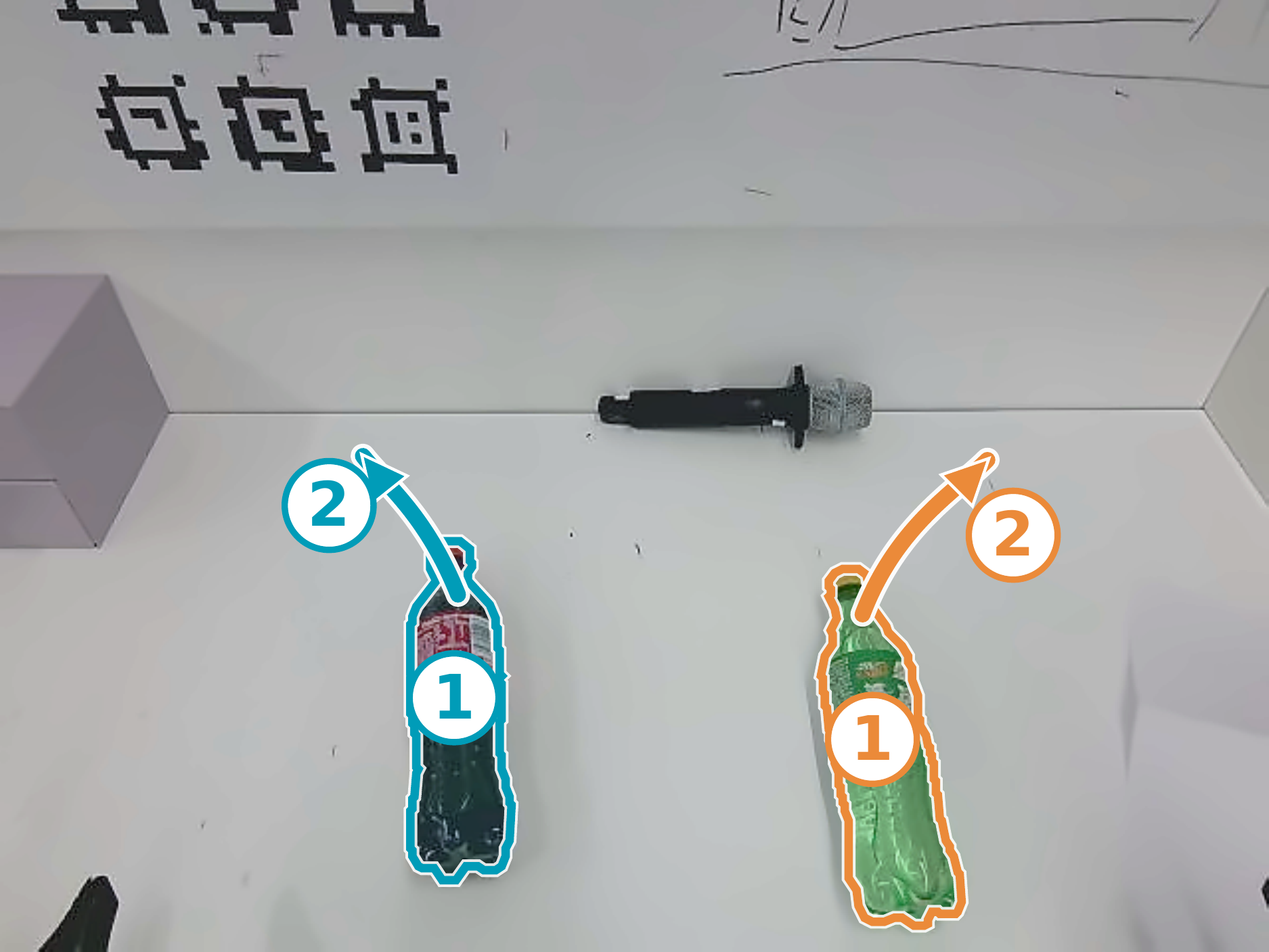}}{a}{Pick bottles}\hfill%
  \taskpanel{\includegraphics[width=\linewidth]{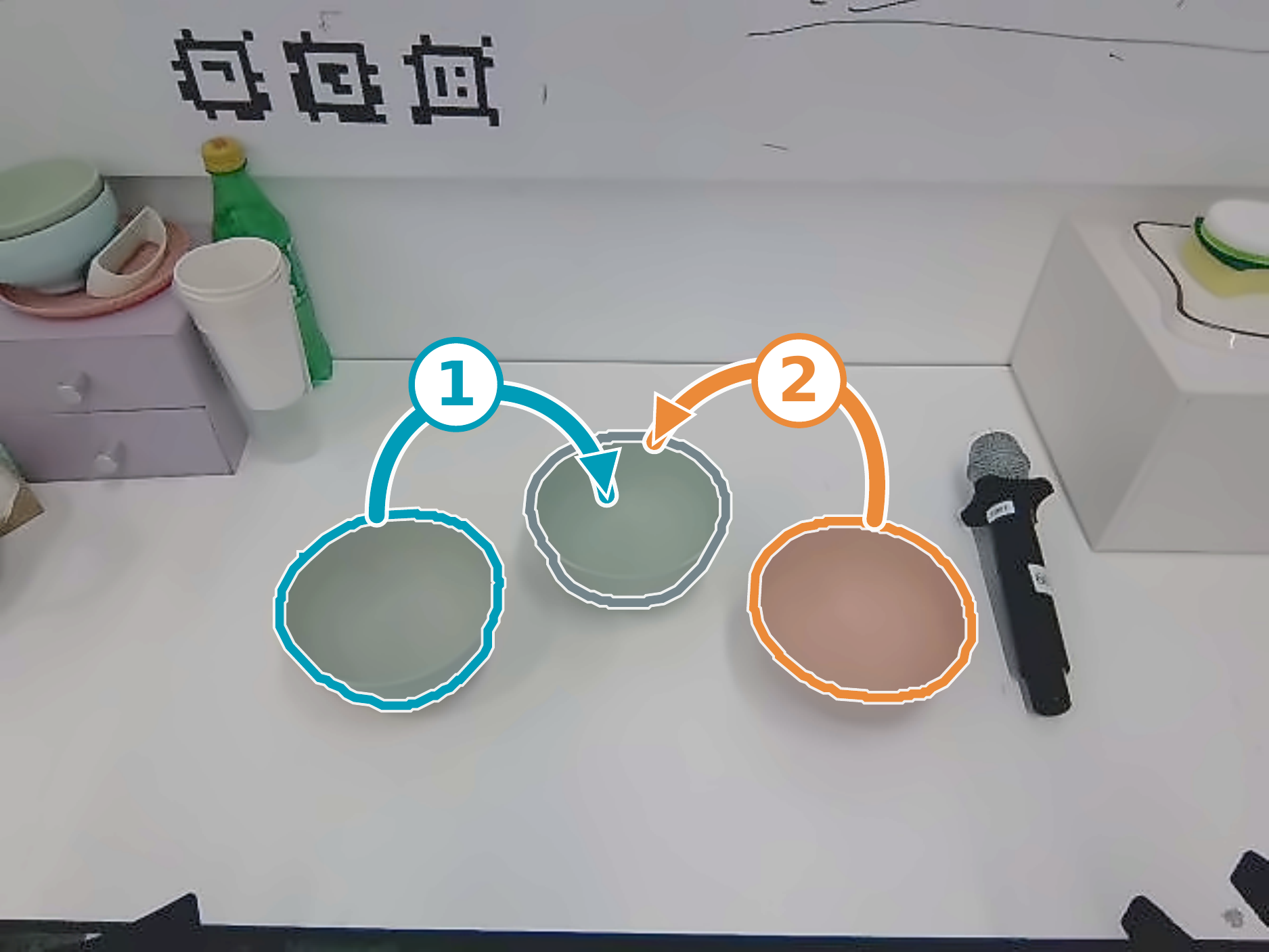}}{b}{Stack bowls}\hfill%
  \taskpanel{\includegraphics[width=\linewidth]{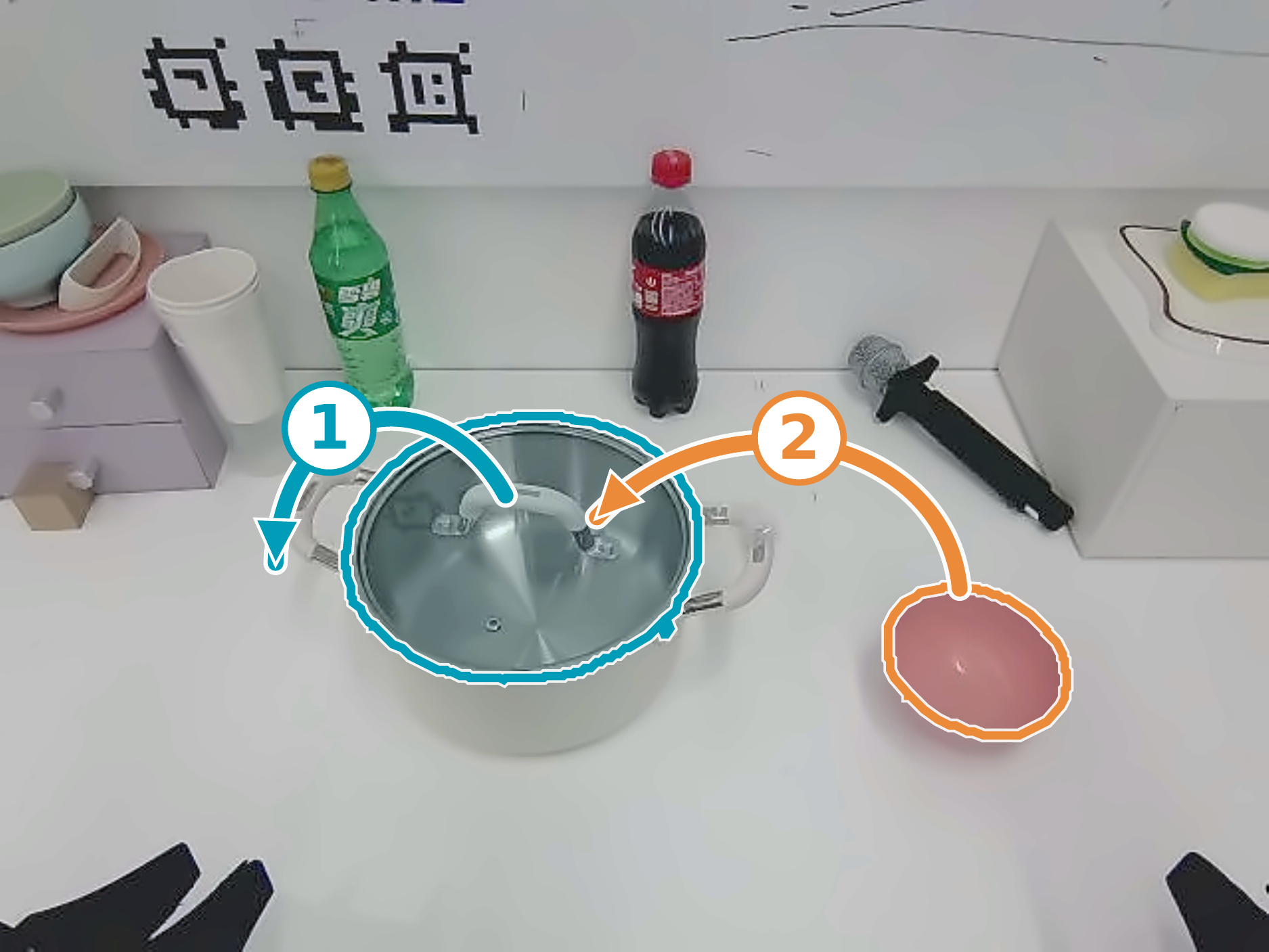}}{c}{Place bowl}\hfill%
  \taskpanel{\includegraphics[width=\linewidth]{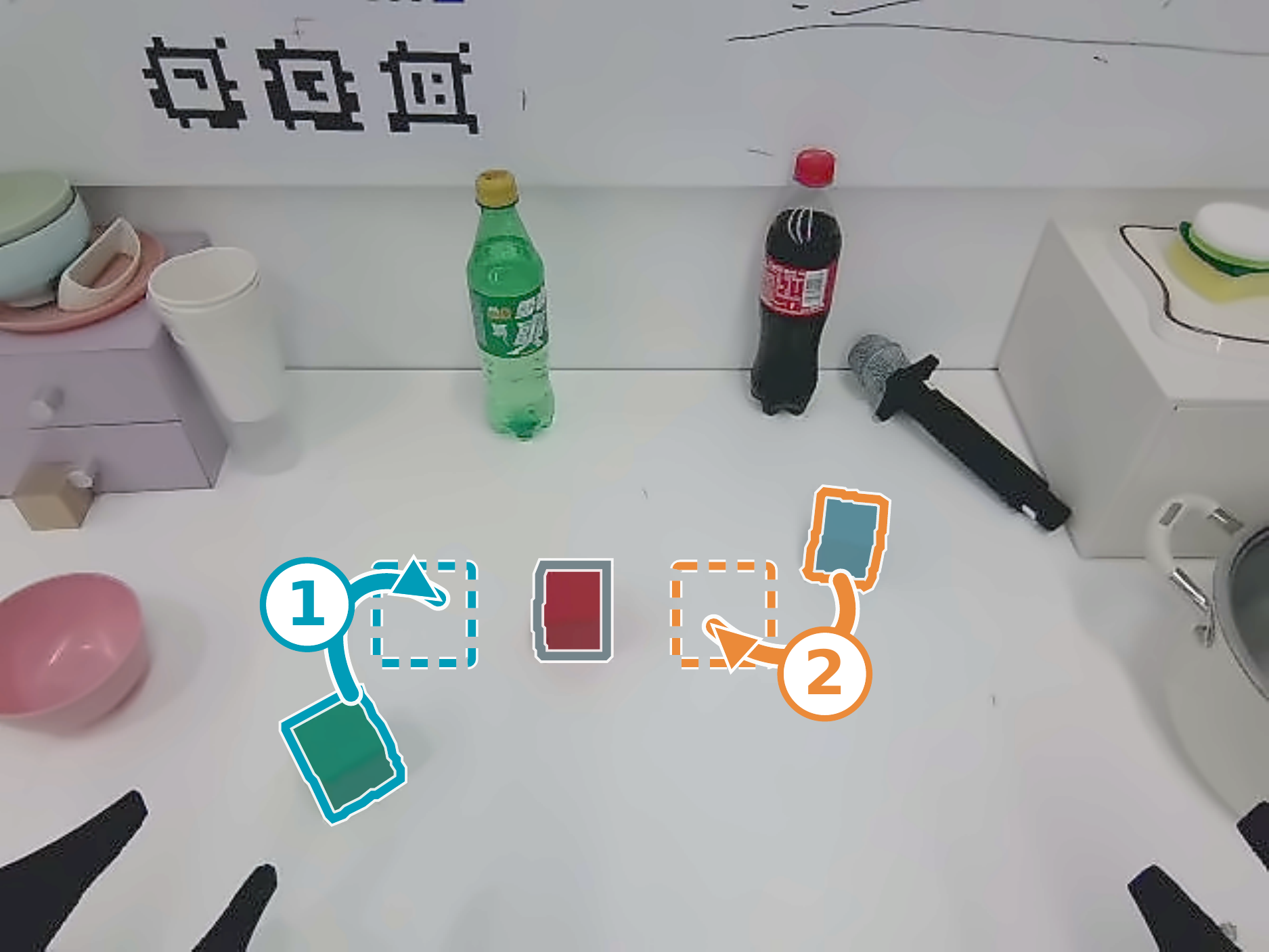}}{d}{Align blocks}\par
  \vspace{3pt}
  \taskpanel{\includegraphics[width=\linewidth]{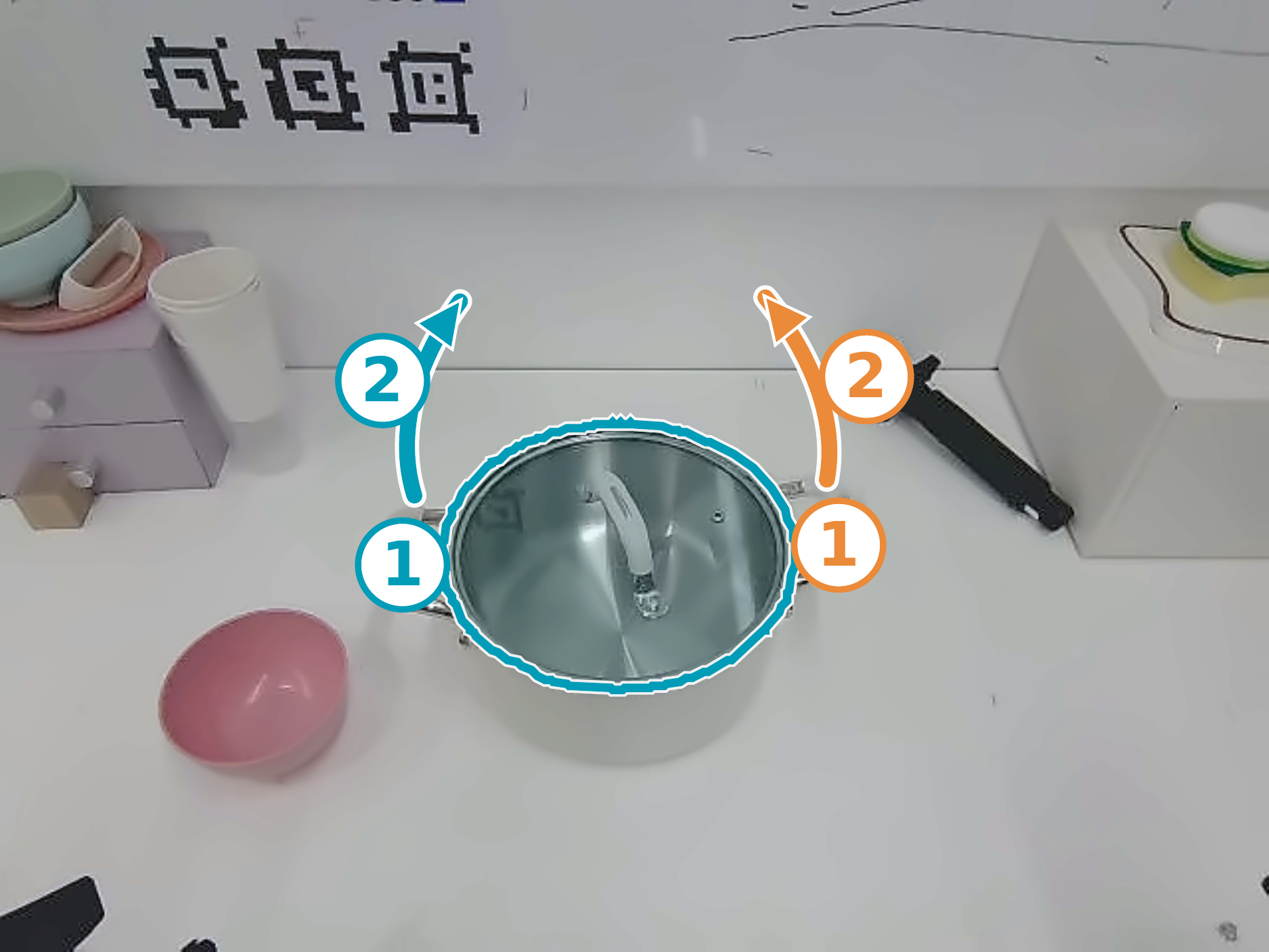}}{e}{Lift pot}\hfill%
  \taskpanel{\includegraphics[width=\linewidth]{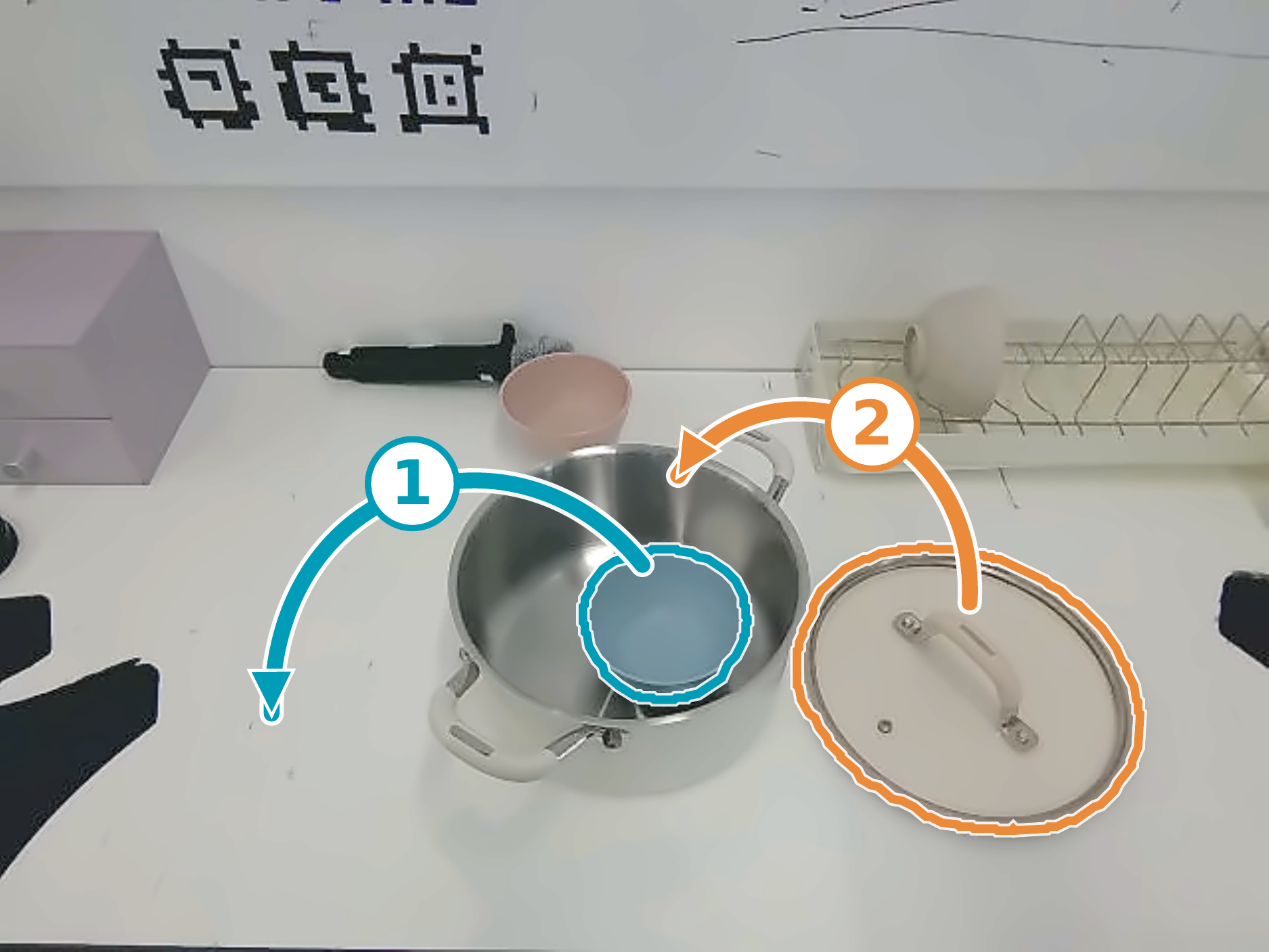}}{f}{Remove bowl}\hfill%
  \taskpanel{\includegraphics[width=\linewidth]{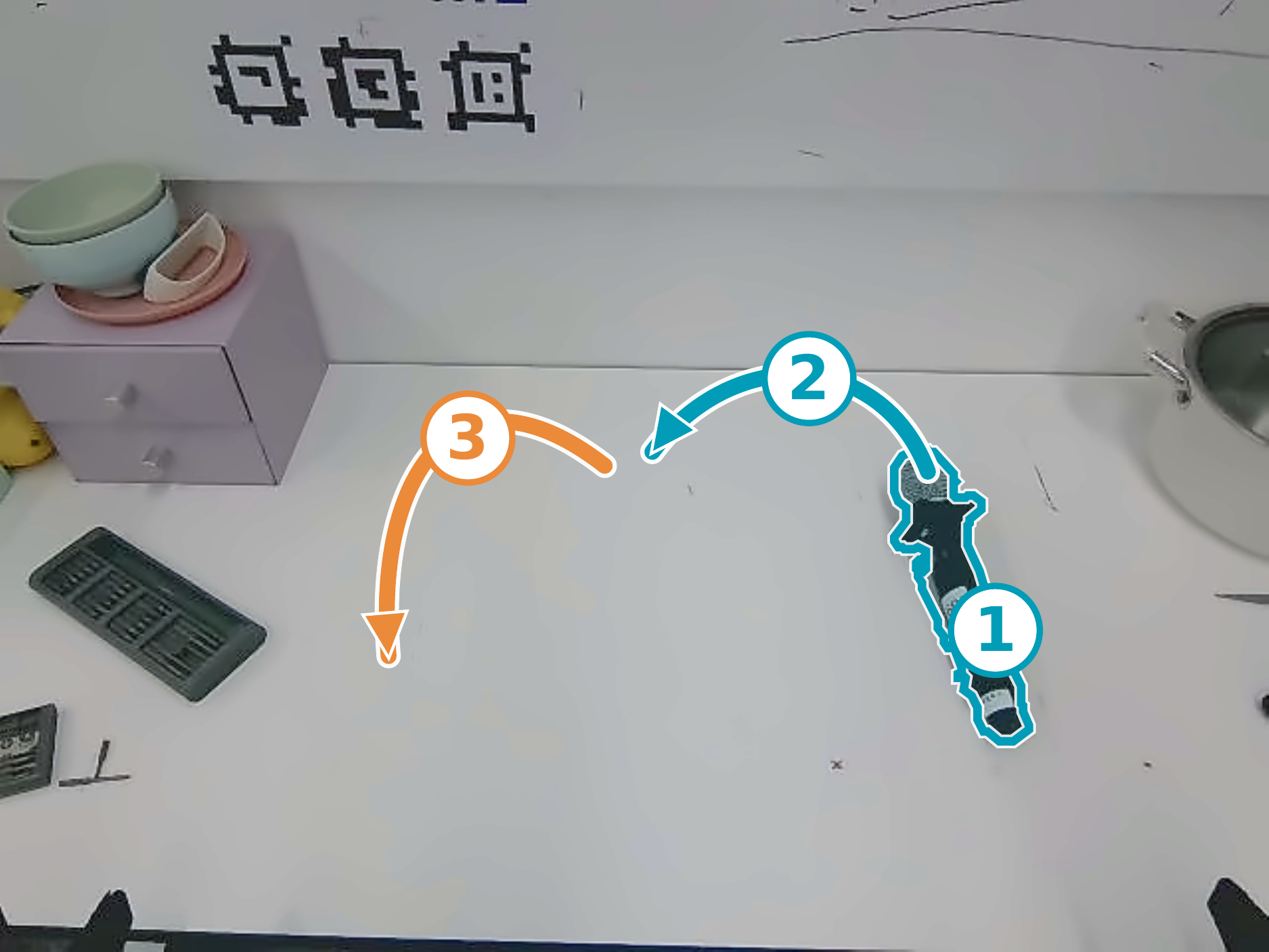}}{g}{Transfer mic}\hfill%
  \taskpanel{\includegraphics[width=\linewidth]{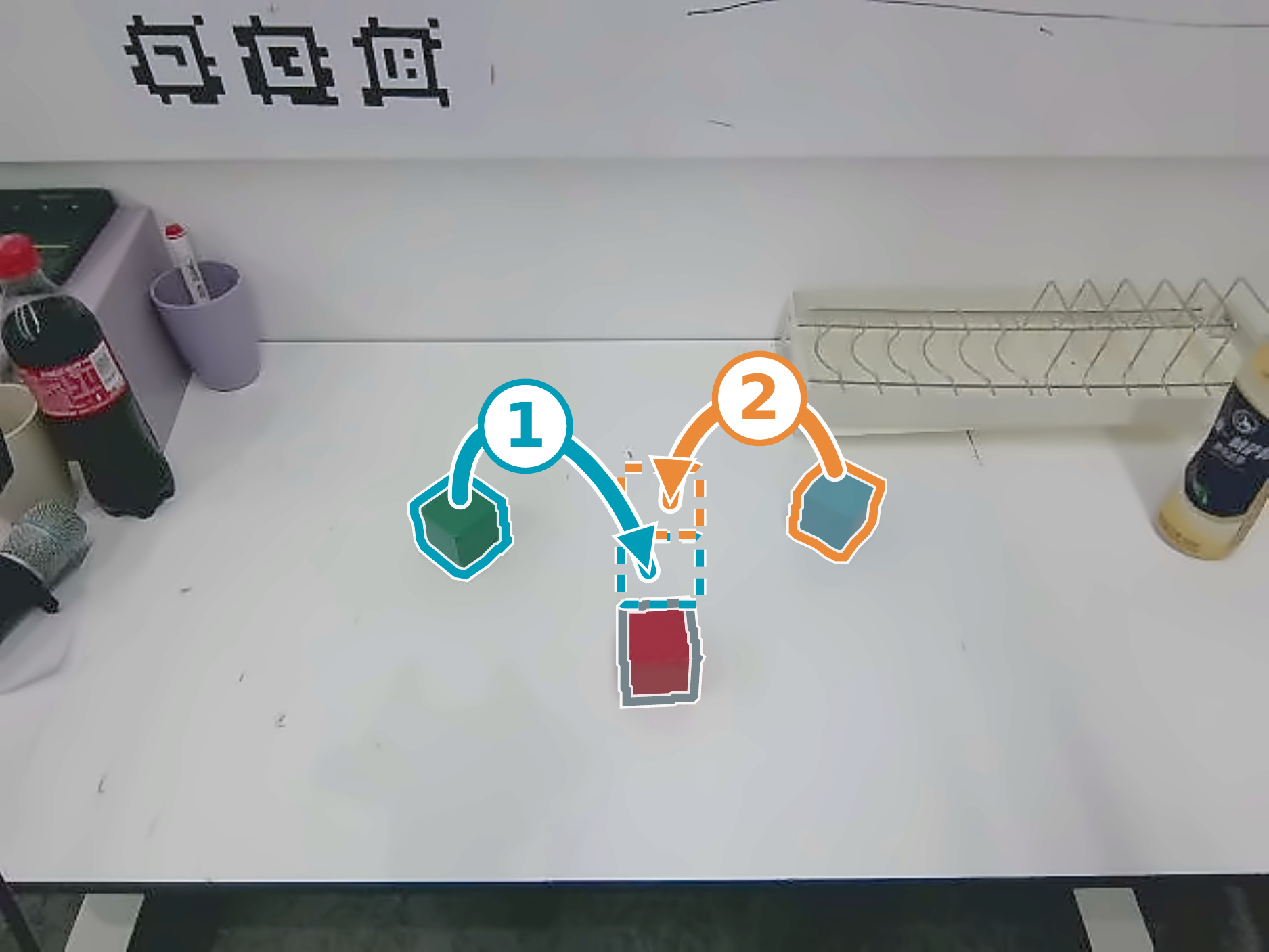}}{h}{Stack blocks}\par
  \endgroup
  \setlength{\abovecaptionskip}{3pt}
  \caption{\textbf{Real-world tasks.}
  (a--d) Base tasks; (e--h) additional tasks for one-shot adaptation.
  Arrows illustrate the intended object motions.}
  \label{fig:realworld-tasks}
\end{figure}

\begin{table}[!t]
  \centering
  \caption{Real-World Success Rates (\%; 20 Trials/Task).}
  \label{tab:realworld-evaluation}
  \label{tab:realworld-replacement}
  \benchmarkTableStyle
  \setlength{\tabcolsep}{1pt}
  \setlength{\aboverulesep}{2pt}
  \setlength{\belowrulesep}{2pt}
  \renewcommand{\arraystretch}{1.16}
  \begin{tabular}{@{}>{\raggedright\arraybackslash}p{48pt}*{4}{>{\centering\arraybackslash}p{24pt}}>{\centering\arraybackslash}p{44pt}>{\centering\arraybackslash}p{52pt}@{}}
    \toprule
    \multirow{2}{*}{Task} & \multicolumn{2}{c}{$\pi_{0.5}$} & \multicolumn{4}{c}{\benchmarkOurs{Ego-MINT}} \\
    \cmidrule(l{1pt}r{2pt}){2-3}\cmidrule(l{2pt}r{1pt}){4-7}
    & 30R & 15R & 30R & 15R & 15R+15H & 5R+25H \\
    \midrule
    Pick bottles & 50 & 30 & 85 & 60 & \textbf{90} & 60 \\
    Stack bowls & 55 & 35 & \textbf{100} & 75 & 95 & 75 \\
    Place bowl & 30 & 20 & \textbf{95} & 70 & 90 & 80 \\
    Align blocks & 35 & 25 & \textbf{85} & 55 & 70 & 60 \\
    \midrule
    Average & 42.5 & 27.5 & \textbf{91.25} & 65 & \underline{86.25} & 68.75 \\
    \bottomrule
  \end{tabular}
\end{table}

\noindent\textbf{Training Data.}
We select four base tasks (Fig. \ref{fig:realworld-tasks}, first row), testing object grasping (\textit{Pick bottles}), stable stacking (\textit{Stack bowls}), bimanual coordination (\textit{Place bowl}), and precise spatial alignment (\textit{Align blocks}).
We collect 30 robot and 30 human demonstrations per base task, where human data are videos without action labels.
The notation $n$R+$m$H denotes training with $n$ robot and $m$ human demonstrations per task.
In the four one-shot adaptation tasks (Fig. \ref{fig:realworld-tasks}, second row), we only provide 1 robot demo, coupled with 15 human videos.

\noindent\textbf{Baselines and Setup.}
We evaluate Ego-MINT and $\pi_{0.5}$ on a dual-arm robot with robot-only demonstrations (30R, 15R), and mixed robot--human data (15R+15H, 5R+25H).
Each setting is tested over 20 trials per task with unseen layouts and object positions.
For one-shot adaptation, we joint train on the four base tasks first, then continue training either using the single robot demo (\emph{One-shot}), or adding 15 human videos per task (\emph{One-shot + H}).
The new stacking task is evaluated at two stages: \textit{Stack 2 blocks} and \textit{Stack 3 blocks}.

\noindent\textbf{Results.}
Ego-MINT outperforms $\pi_{0.5}$ on all four base tasks, averaging 91.25\% versus 42.5\% with 30R and 65\% versus 27.5\% with 15R (Table~\ref{tab:realworld-evaluation}).
Adding 15 human demonstrations to the same 15R raises success to 86.25\%, a gain of 21.25 percentage points without additional robot data.
Replacing half of the 30 robot demonstrations with human demonstrations yields 86.25\% success versus 91.25\% for 30R, retaining most performance while halving robot data collection.
With only 5 robot demonstrations, 5R+25H achieves 68.75\%, exceeding robot-only 15R (65\%).
This supports effective utilization of human experience when robot data are scarce.

\begin{table}[!htbp]
  \centering
  \caption{One-Shot Adaptation: Success Rates (\%; 20 Trials/Task).}
  \label{tab:oneshot-evaluation}
  \benchmarkTableStyle
  \setlength{\tabcolsep}{1pt}
  \renewcommand{\arraystretch}{1.08}
  \begin{tabularx}{\linewidth}{@{}>{\raggedright\arraybackslash}p{60pt}*{5}{>{\centering\arraybackslash}X}@{}}
    \toprule
    Setting & \shortstack{Lift\\pot} & \shortstack{Remove\\bowl} & \shortstack{Transfer\\mic} & \shortstack{Stack 2\\blocks} & \shortstack{Stack 3\\blocks} \\
    \midrule
    One-shot & 20 & 5 & 0 & 10 & 0 \\
    \benchmarkOurs{One-shot + H} & 65 & 35 & 10 & 60 & 20 \\
    \bottomrule
  \end{tabularx}
\end{table}

\noindent\textbf{One-Shot Adaptation.}
With only one robot demo, adding 15 human videos improves success on all four new tasks (Table~\ref{tab:oneshot-evaluation}; Fig.~\ref{fig:realworld-tasks}(e--h)).
Success rises from 20\% to 65\% for \textit{Lift pot} and from 10\% to 60\% for \textit{Stack 2 blocks}.
These gains highlight the value of human experience for cross-task transfer.
However, improvements remain limited on tasks demanding precise manipulation: \textit{Transfer mic} and \textit{Stack 3 blocks} reach only 10\% and 20\% success, respectively.
This shows, while human experience support behavioral transfer, precise execution still requires sufficient same-embodiment demonstrations.

\section{Conclusion \& Limitations}
\label{sec:conclusion}

We presented Ego-MINT, a framework for learning transferable behavioral knowledge from human demonstrations and grounding it in robot execution.
By aligning visual and action representations through shared behavioral intent, Ego-MINT enables learning across embodiments and supervision levels.
Our results demonstrate the value of human demonstrations for generalization to new tasks and execution conditions under limited robot supervision.
These findings support shared behavioral intent as a basis for transferring human experience to robot manipulation.

The approach remains dependent on demonstration coverage and quality, with limited improvements on tasks requiring fine manipulation precision.
Future work should integrate human experience with physical feedback from robot interaction to improve behavioral transfer and execution accuracy.

\clearpage
\raggedbottom
\begingroup
\raggedright
\bibliographystyle{plainnat}
\bibliography{references_paper}

\begin{thebibliography}{27}
\providecommand{\natexlab}[1]{#1}
\providecommand{\url}[1]{\texttt{#1}}
\expandafter\ifx\csname urlstyle\endcsname\relax
  \providecommand{\doi}[1]{doi: #1}\else
  \providecommand{\doi}{doi: \begingroup \urlstyle{rm}\Url}\fi

\bibitem[Beyer et~al.(2024)Beyer, Steiner, Pinto, et~al.]{beyer2024paligemma}
Lucas Beyer, Andreas Steiner, Andr{\'e}~Susano Pinto, et~al.
\newblock Paligemma: A versatile 3b vlm for transfer.
\newblock \emph{arXiv preprint arXiv:2407.07726}, 2024.

\bibitem[Bjorck et~al.(2025)Bjorck, Casta{\~n}eda, Cherniadev,
  et~al.]{bjorck2025gr00t}
Johan Bjorck, Fernando Casta{\~n}eda, Nikita Cherniadev, et~al.
\newblock Gr00t n1: An open foundation model for generalist humanoid robots.
\newblock \emph{arXiv preprint arXiv:2503.14734}, 2025.

\bibitem[Chen et~al.(2026)Chen, Chen, Qiu, et~al.]{chen2026unit}
Boyu Chen, Yi~Chen, Lu~Qiu, et~al.
\newblock Unit: Toward a unified physical language for human-to-humanoid policy
  learning and world modeling.
\newblock \emph{arXiv preprint arXiv:2604.19734}, 2026.

\bibitem[Chen et~al.(2025)Chen, Chen, Chen, et~al.]{chen2025robotwin2}
Tianxing Chen, Zanxin Chen, Baijun Chen, et~al.
\newblock {RoboTwin 2.0}: A scalable data generator and benchmark with strong
  domain randomization for robust bimanual robotic manipulation.
\newblock \emph{arXiv preprint arXiv:2506.18088}, 2025.

\bibitem[Fang et~al.(2024)Fang, Fang, Tang, et~al.]{fang2024rh20t}
Hao-Shu Fang, Hongjie Fang, Zhenyu Tang, et~al.
\newblock Rh20t: A comprehensive robotic dataset for learning diverse skills in
  one-shot.
\newblock In \emph{2024 IEEE International Conference on Robotics and
  Automation (ICRA)}, pages 653--660. IEEE, 2024.

\bibitem[Fei et~al.(2025)Fei, Wang, Shi, et~al.]{fei2025libero}
Senyu Fei, Siyin Wang, Junhao Shi, et~al.
\newblock Libero-plus: In-depth robustness analysis of vision-language-action
  models.
\newblock \emph{arXiv preprint arXiv:2510.13626}, 2025.

\bibitem[Grauman et~al.(2022)Grauman, Westbury, Byrne,
  et~al.]{grauman2022ego4d}
Kristen Grauman, Andrew Westbury, Eugene Byrne, et~al.
\newblock Ego4d: Around the world in 3,000 hours of egocentric video.
\newblock In \emph{Proceedings of the IEEE/CVF conference on computer vision
  and pattern recognition}, pages 18995--19012, 2022.

\bibitem[Hoque et~al.(2026)Hoque, Huang, Yoon, et~al.]{hoque2026egodex}
Ryan Hoque, Peide Huang, David Yoon, et~al.
\newblock Egodex: Learning dexterous manipulation from large-scale egocentric
  video.
\newblock In \emph{International Conference on Learning Representations},
  volume 2026, pages 4218--4237, 2026.

\bibitem[Huang et~al.(2026)Huang, Zeng, Tang, et~al.]{huang2026mimic}
Renming Huang, Chendong Zeng, Wenjing Tang, et~al.
\newblock Mimic intent, not just trajectories.
\newblock \emph{arXiv preprint arXiv:2602.08602}, 2026.

\bibitem[Kareer et~al.(2025)Kareer, Patel, Punamiya,
  et~al.]{kareer2025egomimic}
Simar Kareer, Dhruv Patel, Ryan Punamiya, et~al.
\newblock Egomimic: Scaling imitation learning via egocentric video.
\newblock In \emph{2025 IEEE International Conference on Robotics and
  Automation (ICRA)}, pages 13226--13233. IEEE, 2025.

\bibitem[Khazatsky et~al.(2024)Khazatsky, Pertsch, Nair,
  et~al.]{khazatsky2024droid}
Alexander Khazatsky, Karl Pertsch, Suraj Nair, et~al.
\newblock Droid: A large-scale in-the-wild robot manipulation dataset.
\newblock \emph{arXiv preprint arXiv:2403.12945}, 2024.

\bibitem[Li et~al.(2026)Li, Deng, Liang, et~al.]{li2026scalable}
Qixiu Li, Yu~Deng, Yaobo Liang, et~al.
\newblock Scalable vision-language-action model pretraining for robotic
  manipulation with real-life human activity videos.
\newblock In \emph{2026 IEEE International Conference on Robotics and
  Automation (ICRA)}, pages 6303--6310. IEEE, 2026.

\bibitem[Liu et~al.(2023)Liu, Zhu, Gao, et~al.]{liu2023libero}
Bo~Liu, Yifeng Zhu, Chongkai Gao, et~al.
\newblock {LIBERO}: Benchmarking knowledge transfer for lifelong robot
  learning.
\newblock In \emph{Advances in Neural Information Processing Systems},
  volume~36, pages 44776--44791, 2023.

\bibitem[Mandlekar et~al.(2023)Mandlekar, Nasiriany, Wen,
  et~al.]{mandlekar2023mimicgen}
Ajay Mandlekar, Soroush Nasiriany, Bowen Wen, et~al.
\newblock {MimicGen}: A data generation system for scalable robot learning
  using human demonstrations.
\newblock In \emph{Conference on Robot Learning}, pages 1820--1864, 2023.

\bibitem[Mees et~al.(2022)Mees, Hermann, Rosete-Beas, et~al.]{mees2022calvin}
Oier Mees, Lukas Hermann, Erick Rosete-Beas, et~al.
\newblock Calvin: A benchmark for language-conditioned policy learning for
  long-horizon robot manipulation tasks.
\newblock \emph{IEEE Robotics and Automation Letters}, 7\penalty0 (3):\penalty0
  7327--7334, 2022.

\bibitem[Nasiriany et~al.(2026)Nasiriany, Nasiriany, Maddukuri,
  et~al.]{nasiriany2026robocasa365}
Soroush Nasiriany, Sep Nasiriany, Abhiram Maddukuri, et~al.
\newblock Robocasa365: A large-scale simulation framework for training and
  benchmarking generalist robots.
\newblock In \emph{International Conference on Learning Representations},
  volume 2026, pages 98643--98667, 2026.

\bibitem[{Physical Intelligence} et~al.(2025){Physical Intelligence}, Black,
  Brown, et~al.]{intelligence2025pi_}
{Physical Intelligence}, Kevin Black, Noah Brown, et~al.
\newblock {$\pi_{0.5}$}: A vision-language-action model with open-world
  generalization.
\newblock \emph{arXiv preprint arXiv:2504.16054}, 2025.

\bibitem[Punamiya et~al.(2026)Punamiya, Kareer, Liu,
  et~al.]{punamiya2026egoverse}
Ryan Punamiya, Simar Kareer, Zeyi Liu, et~al.
\newblock Egoverse: An egocentric human dataset for robot learning from around
  the world.
\newblock \emph{arXiv preprint arXiv:2604.07607}, 2026.

\bibitem[{Reka AI}(2026)]{RekaDaily-10k}
{Reka AI}.
\newblock Rekadaily-10k: Collecting 10,000+ hours of egocentric household
  manipulation data, 2026.

\bibitem[Tian et~al.(2026)Tian, Yang, Xie, et~al.]{tian2026interndata}
Yang Tian, Yuyin Yang, Yiman Xie, et~al.
\newblock Interndata-a1: Pioneering high-fidelity synthetic data for
  pre-training generalist policy.
\newblock In \emph{Proceedings of the IEEE/CVF Conference on Computer Vision
  and Pattern Recognition}, pages 976--985, 2026.

\bibitem[Van Den~Oord et~al.(2017)Van Den~Oord, Vinyals, et~al.]{van2017neural}
Aaron Van Den~Oord, Oriol Vinyals, et~al.
\newblock Neural discrete representation learning.
\newblock \emph{Advances in neural information processing systems}, 30, 2017.

\bibitem[Yang et~al.(2025)Yang, Liu, Guo, et~al.]{yang2025egolife}
Jingkang Yang, Shuai Liu, Hongming Guo, et~al.
\newblock Egolife: Towards egocentric life assistant.
\newblock In \emph{2025 IEEE/CVF Conference on Computer Vision and Pattern
  Recognition (CVPR)}, pages 28885--28900. IEEE, 2025.

\bibitem[Yang et~al.(2026)Yang, Zeng, Lin, et~al.]{yang2026abot}
Yandan Yang, Shuang Zeng, Tong Lin, et~al.
\newblock Abot-m0: Vla foundation model for robotic manipulation with action
  manifold learning.
\newblock \emph{arXiv preprint arXiv:2602.11236}, 2026.

\bibitem[Ye et~al.(2026)Ye, Gao, Yang, et~al.]{ye2026starvla}
Jinhui Ye, Ning Gao, Senqiao Yang, et~al.
\newblock Starvla-$\alpha$: Reducing complexity in vision-language-action
  systems.
\newblock In \emph{European Conference on Computer Vision}, pages 351--369.
  Springer, 2026.

\bibitem[Ye et~al.(2025)Ye, Jang, Jeon, et~al.]{ye2025latent}
Seonghyeon Ye, Joel Jang, Byeongguk Jeon, et~al.
\newblock Latent action pretraining from videos.
\newblock In \emph{International Conference on Learning Representations},
  volume 2025, pages 28213--28239, 2025.

\bibitem[Yuan et~al.(2026)Yuan, Liang, Chen, et~al.]{yuan2026qwen}
Haoqi Yuan, Zhixuan Liang, Anzhe Chen, et~al.
\newblock Qwen-robotmanip technical report: Alignment unlocks scale for robotic
  manipulation foundation models.
\newblock \emph{arXiv preprint arXiv:2606.17846}, 2026.

\bibitem[Zhang et~al.(2026)Zhang, Wang, Gao, et~al.]{zhang2026clap}
Chubin Zhang, Jianan Wang, Zifeng Gao, et~al.
\newblock Clap: Contrastive latent action pretraining for learning
  vision-language-action models from human videos.
\newblock \emph{arXiv preprint arXiv:2601.04061}, 2026.

\end{thebibliography}
\endgroup

\end{document}